\documentclass[10pt,twocolumn,letterpaper]{article}

\usepackage[pagenumbers]{cvpr}

\usepackage{makecell}
\usepackage{colortbl}
\definecolor{ctrlsep}{RGB}{226,238,250}
\definecolor{ctrlcomb}{RGB}{253,236,218}

\definecolor{cvprblue}{rgb}{0.21,0.49,0.74}
\usepackage[pagebackref,breaklinks,colorlinks,allcolors=cvprblue]{hyperref}
\newcommand{\mcircle}[1]{\raisebox{1pt}{\textcircled{\raisebox{-.9pt} {#1}}}}
\def\confName{CVPR}
\def\confYear{2027}

\title{MoTIF: Motion, Trajectory, and Identity Factorization \\ for Multi-Subject Video Generation}

\author{
Agneet Chatterjee$^{1,2,*}$ \quad
Chitta Baral$^{1}$ \quad
Yezhou Yang$^{1}$ \quad
Radom\'{\i}r M\v{e}ch$^{2}$ \\
Kevin Blackburn-Matzen$^{2}$ \quad
Matheus Gadelha$^{2}$ \quad
Oindrila Saha$^{2}$ \\[4pt]
$^{1}$Arizona State University \qquad $^{2}$Adobe Research \\[6pt]
\url{https://motif-video.github.io}
}

\begin{document}

\twocolumn[{%
\renewcommand\twocolumn[1][]{#1}%
\maketitle

\begin{center}
    \centering
    \captionsetup{type=figure} 
    \includegraphics[width=1\linewidth]{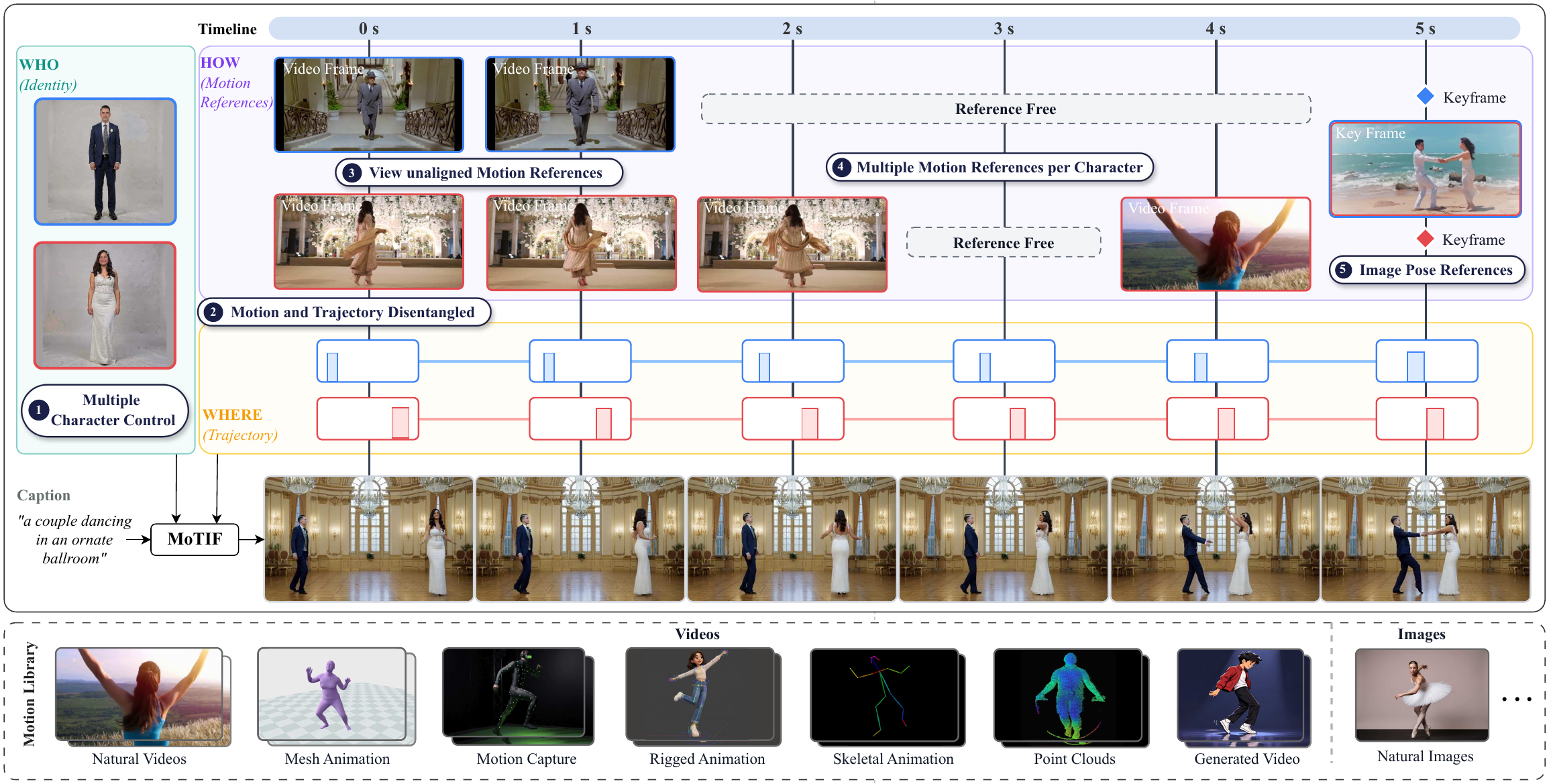}    
    \captionof{figure}{
   \textbf{MoTIF factorizes identity, trajectory and motion control for multi-subject video generation}, enabling \mcircle{1} independent control of multiple characters and \mcircle{2} disentanglement of motion from trajectory.
   Motion references may be \mcircle{3} view unaligned with the generated video. Each character can follow \mcircle{4} several references over time, including videos, \mcircle{5} keyframes, and intervals without reference. MoTIF supports motion references drawn from a diverse library of natural, generated and synthetic sources.
    }
    \label{fig:teaser}
    
\end{center}%
}]

{\renewcommand{\thefootnote}{\fnsymbol{footnote}}\footnotetext[1]{Work done during an internship at Adobe Research.}}

\begin{abstract}
\noindent Controllable video generation methods typically specify motion through references aligned to the output video, coupling articulation to the placement, scale and viewpoint of the reference. This complicates reusing a performance for different characters or composing independently sourced motions in one scene. To address this, we present MoTIF, a multi-subject video generation framework that decouples identity, trajectory and motion, allowing each to be specified independently for every subject. Since paired data for such controls does not exist, we develop an automatic data pipeline that extracts factorized controls from in-the-wild videos, together with modeling representations that keep each control disentangled and bound to its subject. Trained on these controls, MoTIF composes motion videos and pose keyframes along a timeline, and generates coherent motion through intervals without motion control. Compared with state-of-the-art omni video models, MoTIF performs consistently across identity, trajectory and motion control in reconstruction, composition and multi-subject generation. In multi-subject temporal composition, it reduces pose error by 17\% and achieves $2.5\times$ the identity accuracy of the best baseline. Additionally, MoTIF transfers motion in spatially unaligned settings and maintains its performance as the number of subjects increases. Overall, MoTIF enables a compositional workflow for reusing motion references across characters and over time, without requiring spatial alignment with the generated video.
\end{abstract}
\section{Introduction}
\label{sec:intro}

Directing a scene requires choosing characters, shaping their performances, and staging their movements in space and time. These decisions must be coordinated in the final shot, yet remain separately revisable: changing a character's appearance need not alter the choreography, and changing the staging need not require a new performance. Animation and virtual production support this separation by bringing independently developed characters and performances into a shared scene. Recent advances in video generation~\cite{wan2025wan,ltx2} offer the possibility of bringing this compositional workflow to generative models. Yet, despite their impressive visual quality, existing systems often lack the precise and flexible controls needed to support it. Realizing this potential requires generative tools that compose controls from different sources across subjects and time while preserving their correspondence.

Existing approaches to controllable video generation fall short of this goal in different ways. Task-specific methods for motion control~\cite{cheng2025wananimate,yan2026scail2} typically require spatial alignment between the reference and generated videos. For example, a person walking toward the camera in the source video must follow a similar trajectory in the generated video. Omni models~\cite{minimaxh3,geminiomni}, on the other hand, accept diverse multimodal inputs offering greater flexibility, but often depart from the specified constraints. Instead, we seek motion that can be reused across characters, placements and viewpoints, reducing the manual work of re-animating or adjusting captured performances.

To achieve this goal, we present MoTIF, a multi-subject video generation framework that factorizes each subject into three independently specified controls: \emph{who} it is (identity), \emph{where} it moves (trajectory) and \emph{how} it moves (motion). As shown in Figure~\ref{fig:teaser}, this enables (a) spatially unaligned motion control, applying motion to a subject at any location regardless of the reference subject's placement or framing; (b) flexible temporal composition, combining motion videos, pose keyframes and intervals without motion control from different sources; and (c) multi-subject generation, with independent identity, trajectory and motion for each subject.

To enable these capabilities, we design representations that isolate the information relevant to each control while minimizing entanglement with the others. Motion is represented as articulated body poses with normalized body shape, removing scene information and the subject's global position and orientation; this allows motion to be drawn from diverse sources, including videos, images and synthetic animations (Figure~\ref{fig:teaser}). Identity is canonicalized to remove pose and placement, and trajectory is represented by 2D bounding boxes. We further establish explicit correspondences between each subject and its motion, reducing identity leakage in multi-subject settings while enabling flexible assignment of motions across subjects and over time. Finally, we train MoTIF in a self-supervised manner on in-the-wild videos by splitting each subject's motion into segments and rendering each from a randomly rotated viewpoint, while keeping the target video unchanged, encouraging the model to focus on the underlying motion rather than the viewpoint or spatial configuration of the reference.

Compared with state-of-the-art omni video models, MoTIF is the only method that performs consistently across all controls, for single and multiple subjects in diverse evaluation scenarios. We further show that MoTIF transfers motion in spatially unaligned settings: at a $90^\circ$ rotation of the motion reference, it achieves the lowest facing error, 52.7\% lower than the best baseline. When subjects follow several motions in sequence, MoTIF reduces pose error by 17\% and achieves $2.5\times$ the identity accuracy of the best baseline, and it maintains its performance when scaling to multiple subjects. Through qualitative results, we showcase a range of applications enabled by MoTIF and perform extensive ablations to benchmark our design choices. Overall, our contributions are:

\begin{itemize}
    \item We introduce MoTIF, a video generation framework that factorizes identity, trajectory, and motion control, enabling spatially unaligned motion transfer, flexible temporal composition, and multi-subject generation.
    \item We develop a data pipeline that enables the extraction of factorized controls: identity is canonicalized to remove pose and viewpoint, while motion captures only articulation, independent of scene and camera information.
    \item We introduce a control representation that explicitly links each spatiotemporal region to its assigned identity and motion references, enforcing these correspondences through regional attention.
    \item Extensive comparisons with state-of-the-art omni and task-specific methods demonstrate that MoTIF improves motion fidelity, trajectory adherence, and identity correspondence across single and multi-subject settings.
\end{itemize}

\begin{figure*}[t]
  \centering
  \includegraphics[width=\textwidth]{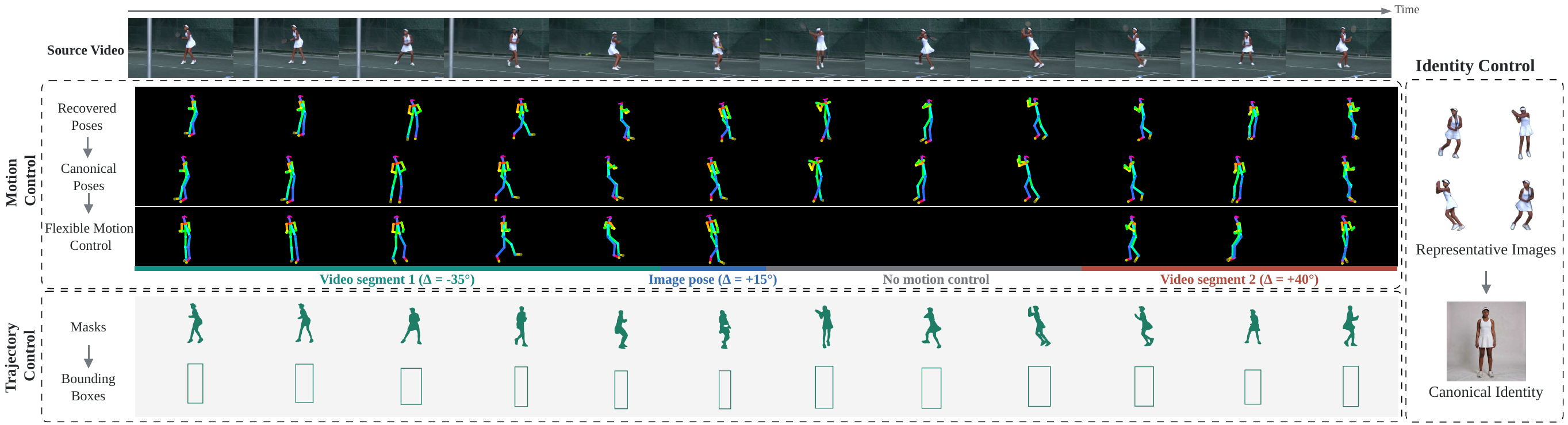}
  \caption{\textbf{Control extraction.} For each subject, we extract motion, trajectory and identity controls from a source video.
  Motion: we recover 3D poses and re-express them as a camera-free, subject-centered skeleton, stripping the subject's placement and viewpoint. The motion is then divided into segments, each rendered independently at its own azimuth offset $\Delta$. Trajectory is represented by bounding boxes derived from segmentation masks, and identity by a canonical image synthesized from representative frames.}
  \label{fig:controls-pipeline}
\end{figure*}

\section{Related Work}
\label{sec:related_work}

\noindent\textbf{Controllable Video Generation.} Large-scale video diffusion transformers such as Wan~\cite{wan2025wan} have made realistic text- and image-to-video generation widely accessible. Building on such backbones, omni models accept diverse multimodal inputs within a single model~\cite{vace,ltx2,minimaxh3,lynnreal,pikaflex,geminiomni}; Bernini~\cite{bernini}, for example, plans the target video with a multimodal LLM before rendering it with a diffusion transformer. While these models accept identity references, poses and boxes together, they do not explicitly associate each subject with its controls. Video Alchemist~\cite{chen2025alchemist} binds each reference image to its entity word in the prompt, but leaves placement and motion uncontrolled. Trajectory-control methods constrain object positions with boxes~\cite{wang2024boximator}, jointly control camera and object motion~\cite{wang2024motionctrl}, or bind each entity's appearance, trajectory and description~\cite{zhang2025tora2}. MotionCanvas~\cite{xing2025motioncanvas} further separates camera, object-global and object-local motion, but represents local motion with sparse point tracks. These methods control object trajectories; MoTIF additionally controls each subject's articulated motion using independent references composed over time.

\noindent\textbf{Character Animation and Motion Transfer.} Pose-guided animation methods animate a reference image with a driving pose sequence~\cite{hu2024animateanyone,zhang2025mimicmotion,tan2025animatexpp,cheng2025wananimate,wang2025unianimatedit}. SCAIL-2~\cite{yan2026scail2} conditions on the driving video in context and routes each driving character's motion to its reference character through binding masks. In these methods, the driving signal is defined in the output frame, so the generated subject inherits the placement, scale and viewpoint of the driving video. RealisMotion~\cite{liang2025realismotion} separates trajectory from action by editing SMPL-X~\cite{pavlakos2019smplx} motion in a 3D reconstruction of the target scene, but generates one subject per pass. Implicit representations learn view-agnostic motion tokens~\cite{fang2026threedimo} or appearance-invariant motion embeddings~\cite{resslerantal2025dismo}, but are not directly editable and do not control the placement and orientation of the generated subject. Most animation methods also either support a single character or degrade when characters interact~\cite{yan2026scail2}; MultiAnimate~\cite{hu2026multianimate} handles multiple characters but conditions on a single reference image containing all of them. In contrast, MoTIF represents motion as an explicit, camera-free, subject-centred skeleton, separating articulation from placement and orientation. It binds each subject's independently specified identity and active motion segment to its box through masked self-attention, while supporting motion control of multiple characters in a video.

\section{Method}
\label{sec:method}

MoTIF addresses controllable multi-subject video generation, with the goal of offering controls that are intuitive, disentangled and easy to author, enabling a user to independently specify \emph{who} each subject is, \emph{where} it is placed and \emph{how} it moves. Formally, each subject is described by its identity ($I_i$), trajectory ($B_i$) and motion ($M_i$), \ie $S_i=(I_i,B_i,M_i)$, where trajectory and motion are specified along the output timeline: $B_i(t)$ is the subject's box at frame $t$, and $M_i$ may combine several motion segments over time (Section~\ref{sec:method:flexible}). Given $N$ subjects and a global caption $c$, a video generative model $\phi$ generates $V\sim\phi(V \mid c, S_{1:N})$ in which every subject adheres to its controls.

\subsection{Extracting Factorized Controls}
\label{sec:method:controls}

Training with paired examples, in which one control changes while the others remain fixed, would directly supervise disentanglement; however, such examples are difficult to obtain at scale. Instead, we extract the controls from in-the-wild videos and design representations that minimise the information shared across them: the identity control does not reveal the subject's pose, and the motion control does not reveal the subject's build or position. Given a video, we first extract per-frame segmentation masks of every subject, from which each subject's controls are derived. Figure~\ref{fig:controls-pipeline} illustrates this extraction pipeline, including how the motion is divided into independently rendered segments to support flexible motion control.

\noindent\textbf{Identity Control}: The identity of a subject ($I_i$) is represented by a single image that specifies \emph{who} the subject is, \ie its appearance, independent of its motion, its position in the frame and the surrounding scene.
Existing methods~\cite{hu2024animateanyone, cheng2025wananimate} take this image from the video itself, which also captures the subject's pose, viewpoint and background, thus entangling them with the subject's identity. Similar to MIMO~\cite{men2025mimo}, we instead construct an identity image that shows only the subject's appearance. Given a video, we divide the interval over which the subject is visible into equal temporal segments and select, from each segment, the frame in which its mask occupies the largest area.
These frames capture the subject's appearance across several poses and viewpoints.
An image editing model then combines these frames into a single front-facing, full-body image of the subject in a neutral A-pose on a grey background, completing parts hidden in individual frames. The resulting identity image retains the subject's appearance, independent of \emph{where} and \emph{how} it moves.

\noindent\textbf{Trajectory Control}: We represent each subject's trajectory ($B_i$) as a sequence of 2D bounding boxes specifying \emph{where} it appears in each frame. While segmentation masks provide precise spatial control, their silhouettes also reveal identity and motion cues; bounding boxes specify the occupied region without its detailed outline. We extract the tightest box around the subject's mask in each frame, omitting it when the subject is not visible. We favour 2D over 3D boxes for ease of authoring: users can draw them directly on frames without specifying depth or camera calibration.

\noindent\textbf{Motion Control}: Complementing \emph{who} and \emph{where}, motion control ($M_i$) specifies \emph{how} a subject moves, \ie its articulation over time. To transfer a motion to any subject at any location, the control should carry neither the body nor the location of the subject it was extracted from. For each frame, we estimate the 3D bodies of all subjects with a human mesh recovery model and assign to the subject the body whose projection overlaps its segmentation mask.
To normalise the body, we compute 20 joints covering the head, torso and limbs, $\mathbf{J}_i(t)\in\mathbb{R}^{20\times3}$, using the neutral body shape of a parametric body model, so that the same motion can drive subjects of any build. Joint trajectories are smoothed to reduce jitter and interpolated across frames with missing body detections.
To remove scene and camera information, we express joints in a subject-centred frame,
\begin{equation}
  \hat{\mathbf{J}}_i(t) = \frac{1}{h}\,\mathbf{R}_i\big(\mathbf{J}_i(t) - \mathbf{p}_i(t)\big),
  \label{eq:canonical}
\end{equation}
where subtracting the pelvis $\mathbf{p}_i(t)$ removes the subject's position, and dividing by the neutral body height $h$ expresses motions in units of body height. The rotation $\mathbf{R}_i$ removes the camera's roll and pitch by aligning the vertical axis with the scene's up direction and pointing the depth axis towards the camera.
We then render the canonical joints as a 2D skeleton video, centred on the pelvis and scaled to fit the frame.
A motion from any video can thus drive a new subject placed anywhere by the trajectory control.

\noindent\textbf{Caption}: A vision-language model extracts a structured caption ($c$) from each video, describing the scene and each subject's orientation relative to the camera. Since the motion control is rendered from a randomly rotated viewpoint during training (Section~\ref{sec:method:flexible}), the caption specifies each subject's facing direction.

\begin{figure*}[ht]
  \centering
  \includegraphics[width=\textwidth]{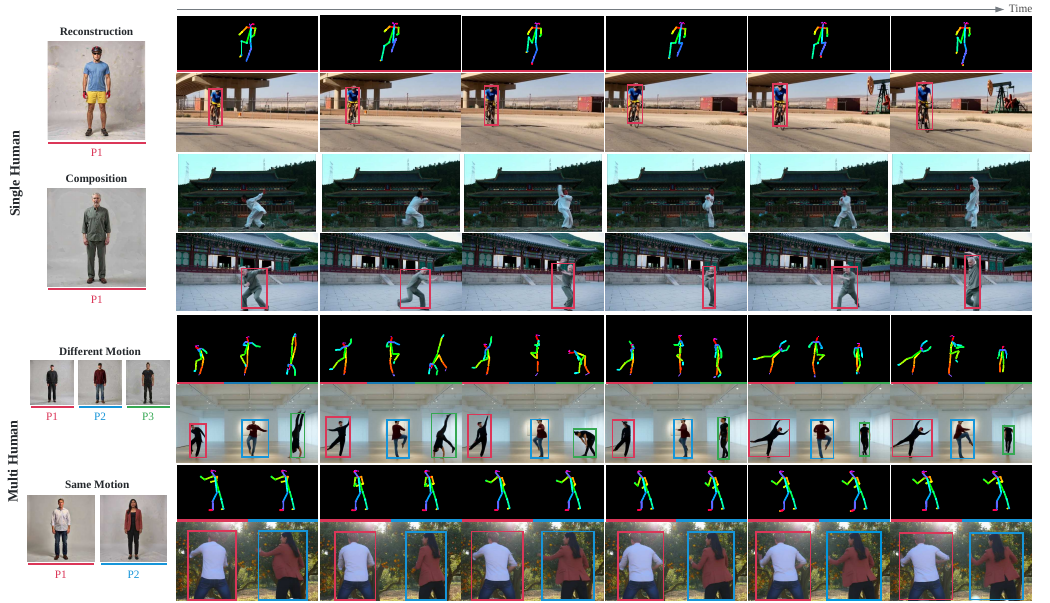}
  \caption{\textbf{Qualitative results of MoTIF.} Single and multi-human generations across different evaluation settings. In each example, the top row shows the motion reference and the bottom row the generated video, with input bounding boxes overlaid for visualization.}
  \label{fig:fig1-table}
\end{figure*}

\subsection{Enabling Flexible Control}
\label{sec:method:flexible}

Beyond a single motion video, a user may specify several motion videos in sequence, a pose at a chosen frame, or intervals without motion control, and combine these within one subject's motion while its identity and trajectory remain separately specified. We represent a video control as a segment containing a pose sequence over an output interval, and an image control as a single-frame segment containing the desired pose; intervals without motion control are left uncovered. The motion control of subject $i$ is thus a set of segments $M_i=\{M_i^k\}$, each active over an interval of output frames and indexed by a $k$ that is unique across all subjects. During training, we derive these segments from in-the-wild videos by partitioning each subject's extracted pose sequence into multi-frame segments (video controls) and single frames (image controls), leaving some intervals without motion control. As shown in Figure~\ref{fig:controls-pipeline}, although these segments originate from one video, each is rendered independently with its own virtual-camera azimuth offset $\Delta$, held fixed within the segment, while the target video remains unchanged. This encourages the model to learn the motion independently of the viewpoint from which the skeleton is rendered. The rendered segments form one time-aligned skeleton video per subject, with black frames in uncovered intervals indicating that no pose is supplied; identity, trajectory and caption conditioning remain available throughout. Since the complete original video remains the training target, the model learns to generate motion through these intervals coherently with the surrounding controlled motion. At inference, a user can therefore assign motion controls from independent sources along the output timeline, without requiring cross-source training pairs.

\subsection{Modeling}
\label{sec:method:model}

\noindent\textbf{In-context Conditioning:} We build on a pretrained latent video diffusion transformer~\cite{peebles2023dit}, conditioned on the caption and the identity, trajectory and motion controls.
Its frozen video VAE encodes the identity images, bounding-box maps and pose videos into latents.
These are embedded as noise-free token sequences, concatenated with caption embeddings and noisy target-video tokens, and processed jointly by the transformer's self-attention layers; only the target-video tokens are denoised.

\noindent\textbf{Subject--Control Correspondence:} Joint self-attention lets the controls interact with the target video but does not specify which identity and motion belong to each subject, so we make this correspondence explicit.
Let $\kappa_i(t)$ be the index of the segment of $M_i$ (Section~\ref{sec:method:flexible}) active at frame $t$, with $\kappa_i(t)=0$ when no motion control is specified.
We define a subject map $C_{\mathrm{id}}$ and a motion map $C_{\mathrm{mo}}$ over pixels $x$ and frames $t$:
\begin{equation}
  \bigl(C_{\mathrm{id}}(x,t),\,C_{\mathrm{mo}}(x,t)\bigr) =
  \begin{cases}
    \bigl(i,\,\kappa_i(t)\bigr), & x \in B_i(t),\\
    (0,\,0), & \text{otherwise},
  \end{cases}
  \label{eq:correspondence}
\end{equation}
where $B_i(t)$ is the bounding box of subject $i$ at frame $t$.
We label the frames of subject $i$'s pose video that render $M_i^k$ with $k$, so that each motion index identifies the pose tokens it refers to.
Representing identity and motion with separate maps allows a subject's motion to change over time, or be absent, while its identity correspondence remains fixed.
In practice, $C_{\mathrm{id}}$ and $C_{\mathrm{mo}}$ are stored in the $R$ and $G$ channels of the bounding-box maps (see Appendix~\ref{sec:supp:arch}). 

\noindent\textbf{Regional Attention:} To enforce the subject--control correspondence, we additionally mask the self-attention so that each target token attends only to the controls of its own subject.
Both maps are projected onto the target-token grid, so that each target token $u$ carries a subject index $C_{\mathrm{id}}(u)$ and a motion index $C_{\mathrm{mo}}(u)$.
Let $A(u,c)\in\{0,1\}$ indicate whether $u$ may attend to the tokens of control $c$.
For identity images and motion segments,
\begin{equation}
  \begin{aligned}
    A(u,I_i)=1 &\iff C_{\mathrm{id}}(u)=i,\\
    A(u,M_i^k)=1 &\iff C_{\mathrm{mo}}(u)=k.
  \end{aligned}
  \label{eq:masking}
\end{equation}
Thus, a target token attends only to its subject's identity image and to the motion segment followed at that frame; since segment indices are unique across subjects, $C_{\mathrm{mo}}(u)$ alone identifies this segment.
Target tokens outside every bounding box attend to no identity image or motion segment, and those in frames without motion control attend to no motion segment.

\subsection{Training}
\label{sec:method:training}

We train in a self-supervised setting: the model learns to generate each video $V$ conditioned on its extracted caption $c$ and subject controls $S_{1:N}$.
We retain the backbone's flow-matching objective~\cite{lipman2023flow} and compute the loss only on target-video tokens, training LoRA adapters~\cite{hu2022lora} in the self-attention layers of the diffusion transformer.

\section{Results and Analysis}
\label{sec:results}

\subsection{Experimental Setup}
\label{sec:results:setup}

Our training data consists of $\sim$19k clips containing $\sim$64k subjects, each segmented and tracked with SAM~3~\cite{carion2025sam3}. Identity images are synthesised with FLUX.2~[klein]~\cite{flux2}, 3D bodies are recovered with Multi-HMR~2~\cite{fiche2026multihmr2} and expressed with the neutral body shape of Anny~\cite{bregier2026anny}, and captions are generated by Qwen3-VL~\cite{bai2025qwen3vl}. Each motion segment is rendered with an azimuth offset $\Delta\sim\mathcal{U}[-60^\circ,60^\circ]$, and each control is independently dropped 10\% of the time during training. Appendix~\ref{sec:supp:eval} details how each evaluation set is built. 

For motion, we estimate 3D poses in the generated and source videos and report the Procrustes-aligned mean per-joint position error (PA-MPJPE, mm), with one alignment per motion segment, and the \% of joints within 100\,mm (PCK). For trajectory, we report the IoU between each subject's detected and input boxes (Box IoU). For identity, we report the CLIP-ReID~\cite{li2023clipreid} similarity ($\times$100) between each generated subject and a real video of its identity (ID). With multiple subjects, we also report ID accuracy (ID acc), the \% of subjects rendered with their assigned identity; subjects that are missing or assigned the wrong identity receive an ID of zero. Unless otherwise specified, MoTIF receives a caption and, for each subject, an identity image, a box trajectory and a subject-centred skeleton video.

\subsection{Joint Identity, Trajectory and Motion Control}
\label{sec:results:joint}

Table~\ref{tab:main} compares MoTIF with omni video models that accept identity, motion and spatial controls on 110 clips. Methods in \colorbox{ctrlcomb}{orange} (\eg, Bernini~\cite{bernini}, VACE-14B~\cite{vace}) accept a single control video, so we draw our skeleton inside the box track; methods in \colorbox{ctrlsep}{blue} (\eg, MiniMax-H3~\cite{minimaxh3}) take identity, pose and box separately, as MoTIF does. For a single subject, we evaluate \emph{reconstruction}, where all controls come from one held-out clip, and \emph{composition}, where the controls are sourced from different clips. For multiple subjects, we use real multi-subject box tracks, with subjects following \emph{different motions} or the \emph{same motion}.

MoTIF is the only method that performs consistently across all three controls, for both single and multiple subjects. It achieves the lowest PA-MPJPE in every setting and the highest PCK. The other methods that take the box separately largely ignore it, whereas MoTIF is on par with methods that receive the box drawn into the pose video. Identity similarity is on par for a single subject, but with multiple subjects MoTIF assigns 98-100\% of identities correctly, supporting the subject--control correspondence of Section~\ref{sec:method:model}. Figure~\ref{fig:fig1-table} shows qualitative results.

\begin{table*}[t]
\centering
\setlength{\tabcolsep}{3pt}
\resizebox{\textwidth}{!}{%
\begin{tabular}{llcccccccccccccccccc}
\toprule
 & & \multicolumn{8}{c}{Single Subject} & \multicolumn{10}{c}{Multi Subject} \\
\cmidrule(lr){3-10}\cmidrule(lr){11-20}
 & & \multicolumn{4}{c}{Reconstruction} & \multicolumn{4}{c}{Composition} & \multicolumn{5}{c}{Different motion} & \multicolumn{5}{c}{Same motion} \\
\cmidrule(lr){3-6}\cmidrule(lr){7-10}\cmidrule(lr){11-15}\cmidrule(lr){16-20}
Method & Input controls & PA-MPJPE$\downarrow$ & PCK$\uparrow$ & Box IoU$\uparrow$ & ID$\uparrow$ & PA-MPJPE$\downarrow$ & PCK$\uparrow$ & Box IoU$\uparrow$ & ID$\uparrow$ & PA-MPJPE$\downarrow$ & PCK$\uparrow$ & Box IoU$\uparrow$ & ID acc$\uparrow$ & ID$\uparrow$ & PA-MPJPE$\downarrow$ & PCK$\uparrow$ & Box IoU$\uparrow$ & ID acc$\uparrow$ & ID$\uparrow$ \\
\midrule
\rowcolor{ctrlsep}\textbf{MoTIF} & text, ID, pose, box & \textbf{61} & \textbf{84} & \textbf{0.82} & \textbf{94.7} & \textbf{106} & \textbf{67} & \underline{0.78} & 90.2 & \textbf{62} & \textbf{86} & \textbf{0.85} & \textbf{98} & \textbf{87.3} & \textbf{97} & \textbf{66} & 0.75 & \textbf{100} & \textbf{88.2} \\
\rowcolor{ctrlsep}MiniMax-H3~\cite{minimaxh3} & text, ID, pose, box & 77 & 77 & 0.31 & \underline{93.7} & \underline{112} & \underline{64} & 0.28 & \textbf{90.8} & 104 & 55 & 0.28 & 45 & 39.9 & 117 & 38 & 0.15 & 45 & 40.4 \\
\rowcolor{ctrlsep}LynnReal-Omni~\cite{lynnreal} & text, ID, pose, box & \underline{66} & \underline{83} & 0.30 & 93.0 & 113 & \underline{64} & 0.31 & 90.5 & 107 & 61 & 0.43 & 62 & 55.3 & 110 & 51 & 0.31 & \underline{58} & \underline{51.5} \\
\rowcolor{ctrlsep}Pika-H3-Flex~\cite{pikaflex} & text, ID, pose, box & 75 & 78 & 0.29 & 93.1 & 117 & 62 & 0.28 & \textbf{90.8} & 103 & 59 & 0.39 & 52 & 46.8 & 111 & 45 & 0.24 & 48 & 42.5 \\
\rowcolor{ctrlcomb}Bernini~\cite{bernini} & text, ID, pose$\circ$box & 69 & \underline{83} & \underline{0.80} & 93.6 & 114 & 63 & 0.76 & \underline{90.6} & \underline{66} & \underline{83} & \underline{0.84} & \underline{72} & \underline{64.8} & \underline{102} & \textbf{66} & \textbf{0.81} & 42 & 37.9 \\
\rowcolor{ctrlcomb}VACE-14B~\cite{vace} & text, ID, pose$\circ$box & 72 & 80 & 0.77 & 92.9 & 118 & 61 & \textbf{0.80} & 89.7 & 67 & \underline{83} & 0.83 & 62 & 54.7 & 116 & 56 & \underline{0.77} & 50 & 43.2 \\
\rowcolor{ctrlcomb}Wan2.2-VACE-Fun~\cite{videoxfun} & text, ID, pose$\circ$box & 69 & 81 & 0.78 & 92.8 & 113 & 62 & 0.76 & 89.6 & 71 & 80 & 0.80 & 52 & 46.7 & 120 & 56 & 0.67 & 42 & 37.5 \\
\rowcolor{ctrlcomb}LTX-2.3~\cite{ltx2} & text, ID, pose$\circ$box & 95 & 68 & 0.75 & 93.6 & 158 & 43 & 0.69 & 90.5 & 85 & 72 & 0.67 & 52 & 46.0 & 117 & 52 & 0.59 & 50 & 44.2 \\
\rowcolor{ctrlcomb}LTX-2.5~\cite{ltx2} & text, ID sheet, pose$\circ$box & 84 & 73 & 0.72 & 90.6 & 133 & 53 & 0.70 & 87.4 & 83 & 77 & 0.78 & 62 & 53.6 & 118 & 55 & 0.58 & 38 & 32.1 \\
\bottomrule
\end{tabular}}
\caption{\textbf{MoTIF achieves state-of-the-art identity, motion and trajectory control.} We compare against leading omni video models; all methods receive the same inputs, adapted to each model's interface. \colorbox{ctrlsep}{Blue}: separate pose and box controls; \colorbox{ctrlcomb}{orange}: skeletons drawn inside the box tracks ($\mathrm{pose}\circ\mathrm{box}$). Best in \textbf{bold}, second best \underline{underlined}.}
\label{tab:main}
\end{table*}

\subsection{Motion Transfer under Spatial Misalignment}
\label{sec:results:misalign}

Motion transfer often requires applying a motion to a subject in a different location or orientation than the reference, \eg, a motion captured from the front may need to be performed by a subject seen from the side. We compare MoTIF with task-specific motion control methods to evaluate their ability to transfer motion across such spatial differences.

\begin{figure}[t]
  \centering
  \captionsetup[subfigure]{font=footnotesize,skip=2pt}
  \includegraphics[width=\linewidth]{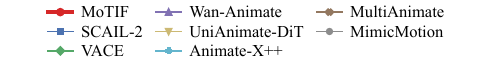}\par
  \begin{subfigure}[t]{0.482\linewidth}
    \centering
    \includegraphics[width=\linewidth]{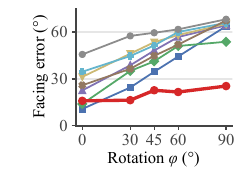}
    \caption{Facing error $\downarrow$}
    \label{fig:orientation-facing}
  \end{subfigure}\hfill
  \vspace{10pt}
  \begin{subfigure}[t]{0.482\linewidth}
    \centering
    \includegraphics[width=\linewidth]{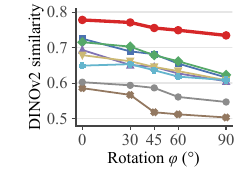}
    \caption{DINOv2 similarity $\uparrow$}
    \label{fig:orientation-appearance}
  \end{subfigure}\par\vspace{2pt}
  \begin{subfigure}[t]{\linewidth}
    \centering
    \includegraphics[width=\linewidth]{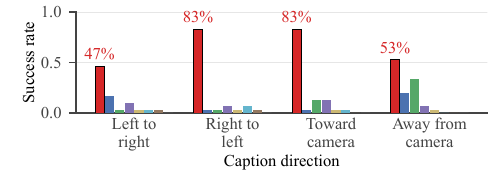}
    \caption{Trajectory success $\uparrow$}
    \label{fig:textloc}
  \end{subfigure}
  \caption{\textbf{MoTIF offers motion transfer under spatial misalignment.}
  (a,b) Baselines are pixel-aligned and follow the orientation of the rotated skeleton, whereas MoTIF can reorient the subject independently of the motion reference, yielding lower facing error and higher DINOv2 similarity.
  (c) The pixel-unaligned design of MoTIF enables text-based trajectory control, whereas motion-only methods remain fixed to the reference placement.
  }
  \label{fig:orientation-robustness}
\end{figure}

\noindent\textbf{Misaligned Orientation.} We extract motion from 50 single-subject clips and rotate the 3D skeleton by up to $90^\circ$ about the vertical axis, keeping all other inputs unchanged. Recovering the source video requires following the articulation without copying the skeleton's orientation. All methods receive the same rotated motion, identity image and caption; MoTIF receives the box track separately, while the baselines receive the skeleton drawn inside it. We measure (a) facing error, the angular difference between the direction the subject faces in the generated and real videos, and (b) DINOv2~\cite{oquab2024dinov2} similarity, the frame-wise cosine similarity between embeddings of the generated and real subject.

\begin{figure}[t]
  \centering
  \includegraphics[width=\columnwidth]{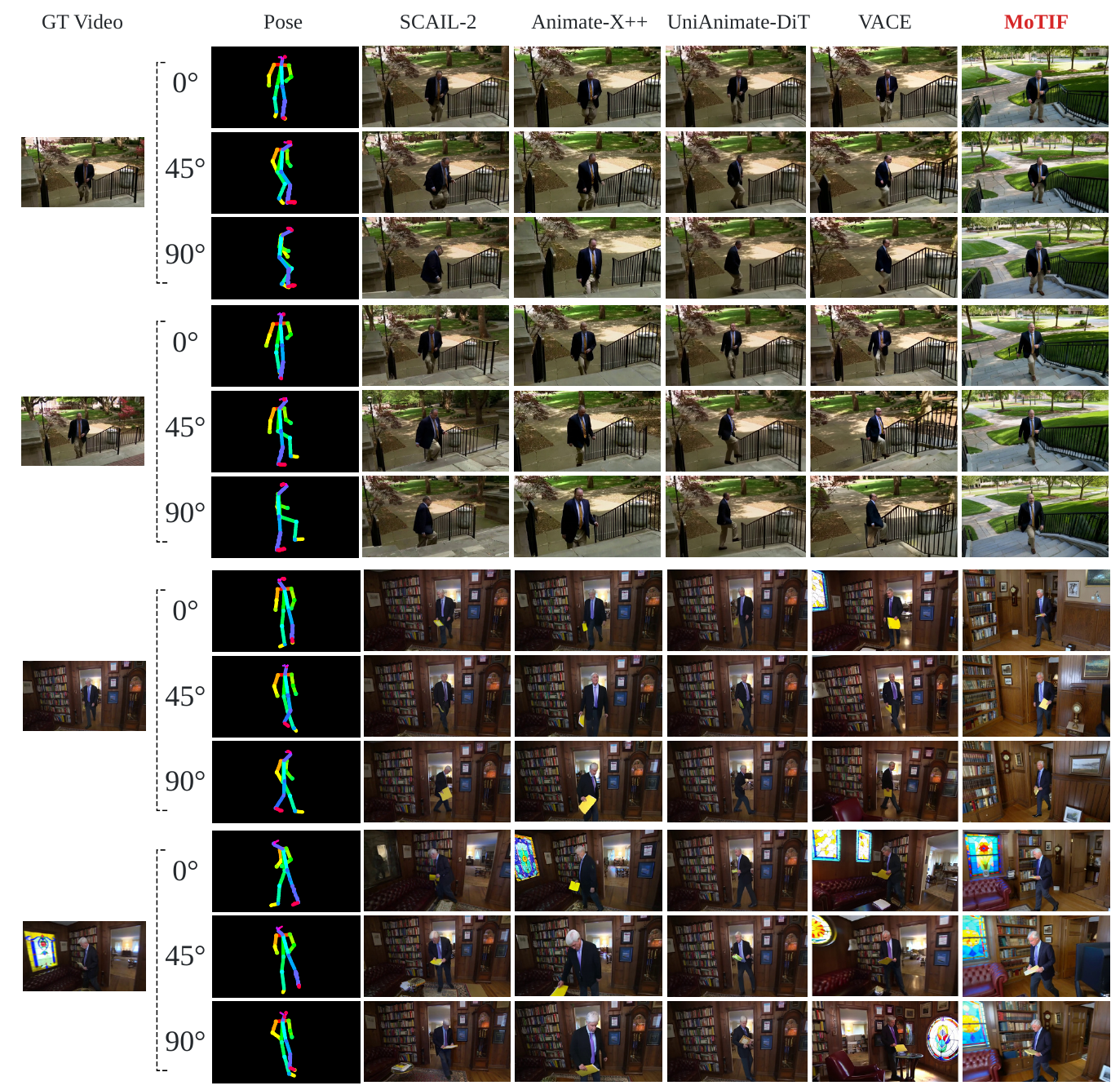}
  \caption{\textbf{Qualitative motion transfer under orientation misalignment.}
  Rows show the skeleton rotated by up to $90^\circ$, with the ground truth video shown for reference. Baselines increasingly follow the rotated skeleton, ignoring the orientation specified in the caption, whereas MoTIF retains the intended orientation while preserving the reference motion.}
  \label{fig:orientation-qualitative}
\end{figure}

From $0^\circ$ to $90^\circ$, MoTIF shows the smallest increase in facing error ($9.5^\circ$) and the lowest error at every rotated angle (Figure~\ref{fig:orientation-robustness}\subref{fig:orientation-facing}). Baselines increasingly follow the skeleton's orientation, whereas MoTIF preserves the subject's original orientation, generalizing to $90^\circ$ despite training offsets limited to $\pm60^\circ$. MoTIF also achieves the highest DINOv2 similarity at every angle, with the smallest relative drop (5.6\%; Figure~\ref{fig:orientation-robustness}\subref{fig:orientation-appearance}), while its articulation accuracy (PA-MPJPE, PCK) remains comparable to the strongest baselines (see Table~\ref{tab:supp:orient} in Appendix~\ref{sec:supp:results}). MoTIF thus transfers the articulation without copying the skeleton's orientation (Figure~\ref{fig:orientation-qualitative}).

\begin{figure}[t]
  \centering
  \includegraphics[width=\columnwidth]{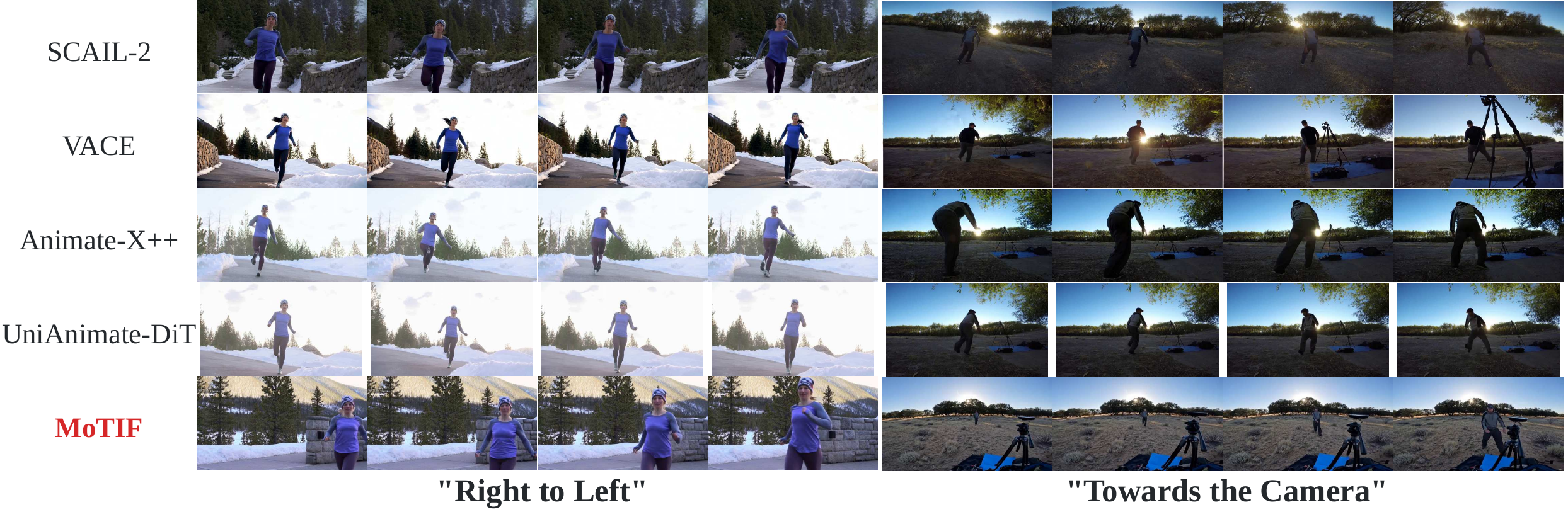}
  \caption{\textbf{MoTIF offers text-based trajectory control.}
  Each method receives centred motion and a text trajectory instruction. Baselines remain at the reference placement, whereas MoTIF follows the instructed path while preserving the reference motion.}
  \label{fig:textloc-qualitative}
\end{figure}

\noindent\textbf{Text Trajectory.} Disentangling articulation and placement enable subject placement through text. We evaluate 50 clips, each with 4 trajectory instructions; all methods receive the same prompt and motion, and MoTIF receives no box trajectory. A video succeeds if the subject moves in the requested direction. MoTIF succeeds in 67\% of cases while the baselines succeed in at most 13\% (Figure~\ref{fig:orientation-robustness}\subref{fig:textloc}) - largely retaining the skeleton's screen position (Figure~\ref{fig:textloc-qualitative}).

\subsection{Flexible Controls}
\label{sec:results:flexible}

\begin{figure*}[t]
\centering
\includegraphics[width=\textwidth]{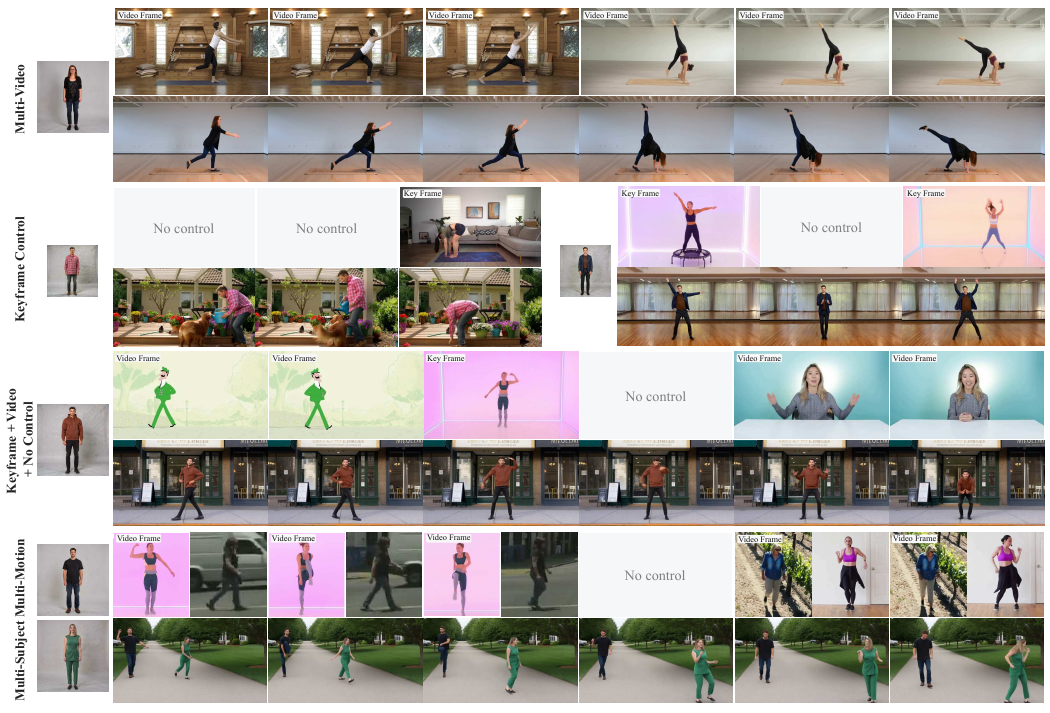}
\caption{\textbf{MoTIF supports flexible motion control.} Qualitative results across diverse settings, where motion control combines videos, keyframes and intervals without motion control. For each example, top rows show motion references and bottom rows the generated video.}
\label{fig:flexible}
\end{figure*}

Table~\ref{tab:multimotion} evaluates temporal composition on 50 clips, where each subject follows several motion references in sequence. MoTIF performs strongly across all three controls, with larger gains in multi-subject settings. For a single subject, it matches the baselines in motion fidelity and identity similarity while adhering to the trajectory far more closely; with multiple subjects, it outperforms them on all metrics, most notably identity correspondence, showing that changing motion references remain associated with the intended subjects. Figure~\ref{fig:flexible} shows MoTIF combining multiple video references, isolated key poses and intervals without motion control, with specifications that can differ across subjects.

\begin{table}[t]
\centering
\setlength{\tabcolsep}{3pt}
\resizebox{\columnwidth}{!}{%
\begin{tabular}{lccccccccc}
\toprule
 & \multicolumn{4}{c}{Single Subject} & \multicolumn{5}{c}{Multi Subject} \\
\cmidrule(lr){2-5}\cmidrule(lr){6-10}
Method & PA-MPJPE$\downarrow$ & PCK$\uparrow$ & Box IoU$\uparrow$ & ID$\uparrow$ & PA-MPJPE$\downarrow$ & PCK$\uparrow$ & Box IoU$\uparrow$ & ID acc$\uparrow$ & ID$\uparrow$ \\
\midrule
\textbf{MoTIF} & \textbf{103} & \underline{64} & \textbf{0.79} & \underline{90.6} & \textbf{114} & \textbf{57} & \textbf{0.78} & \textbf{100} & \textbf{89.2} \\
MiniMax-H3~\cite{minimaxh3} & \underline{105} & \textbf{66} & 0.24 & \underline{90.6} & 145 & 27 & 0.27 & 32 & 29.2 \\
LynnReal-Omni~\cite{lynnreal} & 111 & 62 & \underline{0.25} & \textbf{90.7} & \underline{138} & 33 & \underline{0.37} & 38 & 33.2 \\
Pika-H3-Flex~\cite{pikaflex} & 110 & 62 & 0.24 & \textbf{90.7} & 147 & \underline{35} & \underline{0.37} & \underline{40} & \underline{35.7} \\
\bottomrule
\end{tabular}}
\caption{\textbf{MoTIF enables temporal composition of motion.} Each subject follows several motion references in sequence. MoTIF performs best, with the largest gains for multiple subjects.}
\vspace{-10pt}
\label{tab:multimotion}
\end{table}

\subsection{Scaling to Multiple Subjects}
\label{sec:results:scaling}

\begin{figure}[t]
  \centering
  \includegraphics[width=\columnwidth]{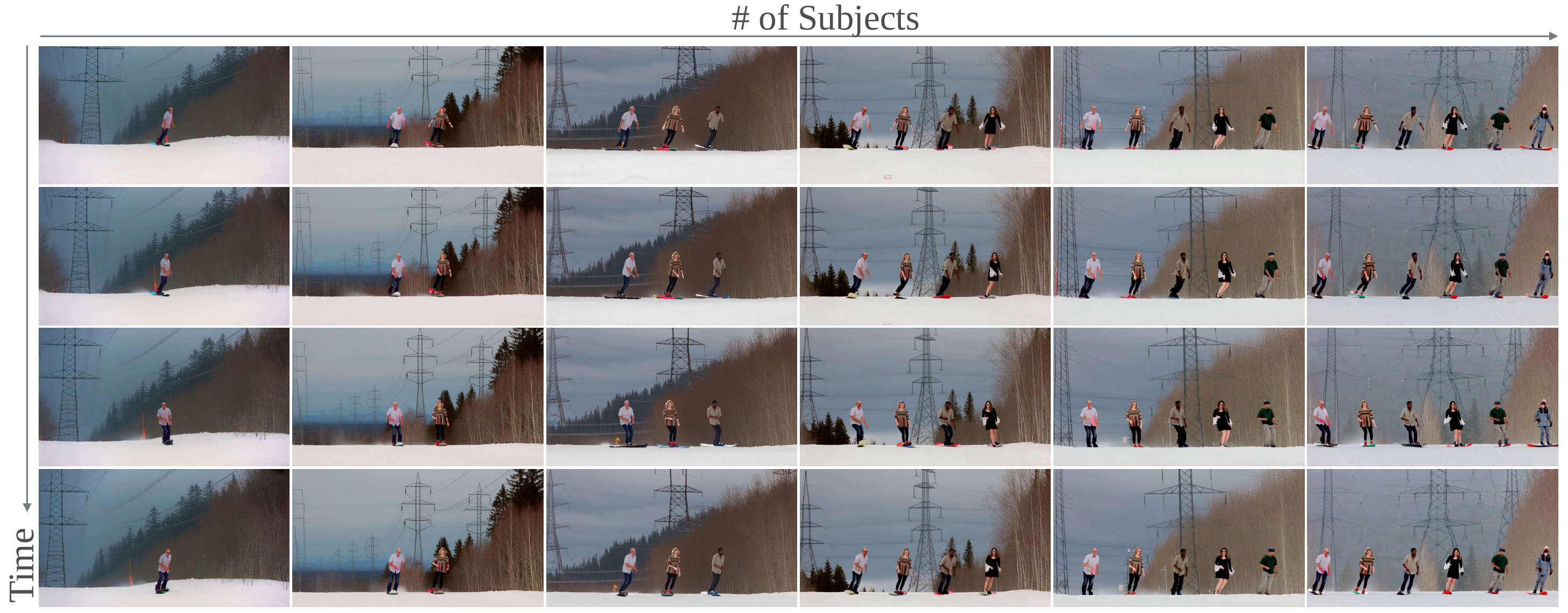}
  \caption{\textbf{Qualitative multi-subject examples.} Scaling from one to six subjects, all subjects consistently follow the same motion that was prescribed while keeping their own identities.}
  \label{fig:multihuman-qualitative}
\end{figure}

We study how MoTIF scales by increasing the number of subjects performing the same motion. Performance remains stable (Table~\ref{tab:multihuman-scaling}): as we scale subjects, PA-MPJPE increases by only 2.5\,mm and ID accuracy decreases by only 3.6\%. Figure~\ref{fig:multihuman-qualitative} shows subjects retaining distinct identities while following a shared motion.

\begin{table}[t]
\centering
\footnotesize
\setlength{\tabcolsep}{1pt}
\renewcommand{\arraystretch}{1.15}
\begin{tabular*}{\columnwidth}{@{\extracolsep{\fill}}lccccc@{}}
\toprule
\# Subjects & 2 (ref.) & 3 & 4 & 5 & 6 \\
\midrule
PA-MPJPE$\downarrow$ (mm) & $89.3$ & $90.6_{+1.3}$ & $89.8_{+0.5}$ & $93.8_{+4.5}$ & $91.8_{+2.5}$ \\
ID accuracy$\uparrow$ (\%) & $97.4$ & $91.2_{-6.3\%}$ & $97.4_{+0.0\%}$ & $96.8_{-0.5\%}$ & $93.9_{-3.6\%}$ \\
\bottomrule
\end{tabular*}
\caption{\textbf{MoTIF scales consistently to multiple subjects.} Motion fidelity and identity accuracy remain stable as the number of subjects increases from 2 $\rightarrow$ 6.}
\label{tab:multihuman-scaling}
\end{table}

\vspace{-5pt}
\subsection{Ablations}
\label{sec:results:ablations}

We ablate each design choice, comparing every variant with MoTIF at a matched training step. Training without regional attention reduces multi-subject ID accuracy by 43.0\%, with identities swapped for 42\% of subjects, highlighting its role in binding identities to subjects. Replacing the canonical identity image with a crop from a video frame particularly affects composition, reducing PCK by 14.5\% and Box IoU by 0.126: the crop entangles pose and viewpoint with identity, which helps reconstruction, where all controls share a clip (PA-MPJPE $-22.3$\,mm), but fails to generalise across clips. Removing the training azimuth offset ($\Delta=0^\circ$ instead of $\pm60^\circ$) reduces composition Box IoU by 0.214 and weakens viewpoint robustness: rotating the input skeleton by $90^\circ$ increases the facing error by $40.4^\circ$, compared with $15.5^\circ$ for MoTIF. Expanding the range to $\pm90^\circ$ instead increases PA-MPJPE by 6.8\,mm and reduces PCK by 3.8\% on unrotated inputs, so $\pm60^\circ$ balances viewpoint robustness and articulation. Finally, halving the pose-control resolution increases PA-MPJPE by 10.7\,mm and reduces PCK by 5.1\%, while halving the box resolution reduces IoU by 0.107.

\section{Conclusion and Future Work}
\label{sec:conclusion}

We present MoTIF, a framework for controllable multi-subject video generation that disentangles identity, trajectory, and motion, allowing each to be independently specified and composed. Our quantitative and qualitative evaluations demonstrate improved identity preservation, trajectory adherence, and motion fidelity compared to existing video generation methods. By supporting spatially unaligned motion transfer, flexible temporal composition, and multi-subject generation, MoTIF enables creative applications that are difficult to achieve with existing approaches. Future directions include more robust handling of overlapping subjects, 3D bounding boxes for trajectory control, explicit control over facial expressions and more efficient trajectory and motion representations for scalability. We hope MoTIF represents a step toward generative video tools that allow creators to independently author and compose the elements of visual storytelling.

{
    \small
    \bibliographystyle{ieeenat_fullname}
    \bibliography{main}
}

\clearpage
\maketitlesupplementary
\appendix
\renewcommand{\thetable}{S\arabic{table}}
\renewcommand{\thefigure}{S\arabic{figure}}
\setcounter{table}{0}
\setcounter{figure}{0}

\noindent\textbf{Contents}\par\smallskip
\newcommand{\suppentry}[1]{\noindent\hyperref[#1]{\makebox[1.4em][l]{\ref*{#1}}\nameref*{#1}}\dotfill\pageref*{#1}\par}
{\small
\suppentry{sec:supp:arch}
\suppentry{sec:supp:impl}
\suppentry{sec:supp:data}
\suppentry{sec:supp:eval}
\suppentry{sec:supp:results}
}
\medskip

\section{Architecture and Control Encoding}
\label{sec:supp:arch}

\begin{figure*}[!t]
  \centering
  \begin{subfigure}{\textwidth}
    \includegraphics[width=\textwidth]{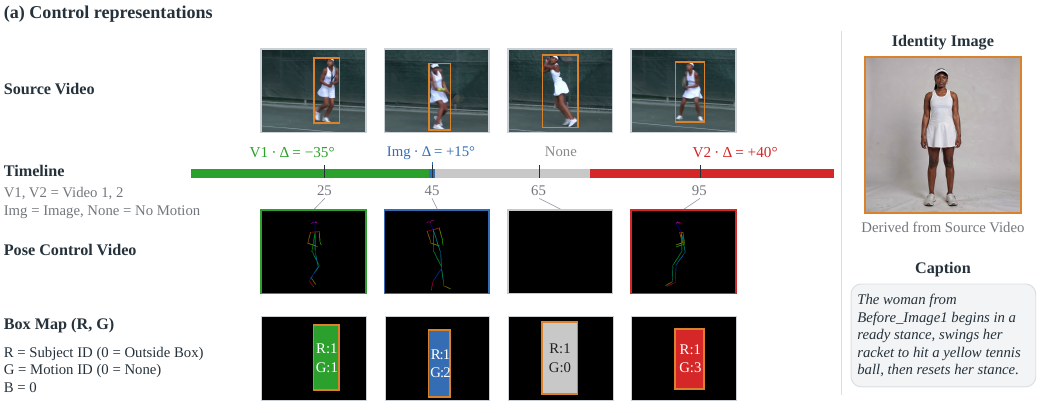}
    \phantomsubcaption\label{fig:supp:arch:controls}
  \end{subfigure}\par\vspace{6pt}
  \begin{subfigure}{\textwidth}
    \includegraphics[width=\textwidth]{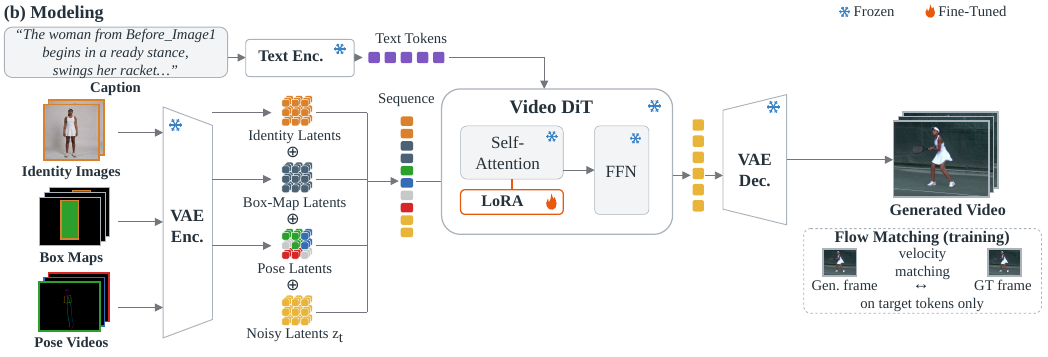}
    \phantomsubcaption\label{fig:supp:arch:model}
  \end{subfigure}\par\vspace{6pt}
  \begin{subfigure}{\textwidth}
    \includegraphics[width=\textwidth]{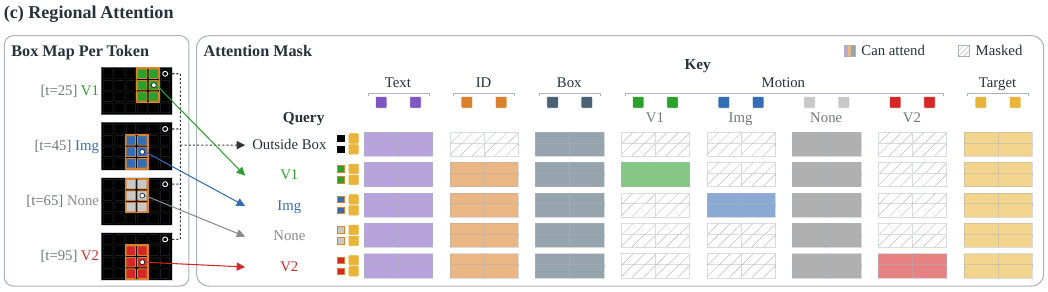}
    \phantomsubcaption\label{fig:supp:arch:attention}
  \end{subfigure}
  \caption{\textbf{MoTIF architecture.} (a)~Controls for one training clip. V1 and V2 are video controls and Img is an image control (Section~\ref{sec:method:flexible}); during training, all segments come from the clip itself, each rendered with its own azimuth offset $\Delta$, while None marks frames without motion control. The box map stores the subject index $C_{\mathrm{id}}$ in $R$ and the motion index $C_{\mathrm{mo}}$ in $G$ (Eq.~\eqref{eq:correspondence}). (b)~Frozen encoders map the caption and controls to tokens, which are concatenated with the noisy target latents into a single sequence; only the LoRA adapters in self-attention are fine-tuned. (c)~Self-attention is regional (Eq.~\eqref{eq:masking}). Each target token (row) reads $(R,G)$ from the box map at its location: inside a subject's box, it attends only to that subject's identity tokens and the pose tokens of its current motion segment; outside every box, it attends to neither.}
  \label{fig:supp:arch}
\end{figure*}

\noindent\textbf{Token sequence.} As illustrated in Figure~\ref{fig:supp:arch}, we concatenate tokens in the order: caption, identity images, box map, per-subject pose videos, and noisy target video. Identity images are encoded at $512\times512$ and videos at $640\times352$, with the VAE and patchification downsampling by $16\times$ spatially and $4\times$ temporally.

\noindent\textbf{Box maps.} We store the subject map $C_{\mathrm{id}}$ and motion map $C_{\mathrm{mo}}$ (Eq.~\eqref{eq:correspondence}) in the $R$ and $G$ channels of a single RGB video, leaving the $B$ channel unused. Each integer index $n$ is encoded as an 8-bit intensity of $10n$ and normalized to $[-1,1]$; during decoding, an intensity $v$ maps back via $n=\mathrm{round}\bigl((v+1)\cdot255/20\bigr)$. Spacing indices by 10 intensity levels makes the encoding robust to resizing while supporting up to 25 motion segments per video. When bounding boxes overlap, the subject with the higher index is drawn last and takes precedence. During training, we randomly dilate each box by 0--20 pixels.

\noindent\textbf{Pose videos.} Each subject's motion segments are rendered as a 20-joint skeleton with neutral body shape, centered in the frame and scaled to fill 90\% of the shorter side. Following Section~\ref{sec:method:flexible}, each segment is rendered from a virtual camera at azimuth offset $\Delta$ and fixed elevation, and each latent frame of the pose video is assigned the index of its active motion segment.

\noindent\textbf{Regional attention.} We decode the $R$ and $G$ channels at full resolution into per-subject and per-segment masks and pool them onto the target-token grid. Masking is applied only between target tokens and identity or pose tokens, with identity masking enforced bidirectionally; control tokens do not attend to one another. To preserve temporal coherence, target tokens attend freely to the caption, the box map, all other target tokens, and pose frames without motion control. Finally, to bound memory as the number of subjects grows, we compute masked attention in chunks over the keys.

\section{Implementation Details}
\label{sec:supp:impl}

\noindent\textbf{Training.} We keep the pretrained diffusion transformer frozen and train LoRA adapters~\cite{hu2022lora} (rank 256, $\alpha=256$) on the query, key, value, and output projections of every self-attention layer. Models are trained for $\sim$8k steps on A100 GPUs in bf16 precision with an effective batch size of 16 and video clips sampled at 24\,fps. We optimize with AdamW (learning rate $10^{-4}$, weight decay $10^{-3}$, gradient clipping at 1.0) using a 50k-step cosine learning-rate schedule without warm-up.

\noindent\textbf{Control sampling.} Following Section~\ref{sec:method:flexible}, we partition each subject's motion during training into 1--3 video controls and 1--5 image controls. In 70\% of clips, video controls include every pose within their interval; in the remaining 30\%, they retain at least 70\% of poses. In roughly 15\% of clips, we leave a quarter-clip interval without motion control so the model learns to synthesize unconstrained transitions.

\noindent\textbf{Inference.} At inference time, we sample with 50 denoising steps and apply classifier-free guidance on the text caption with a scale of 5.0.

\section{Training Data}
\label{sec:supp:data}

\begin{figure*}[t]
  \centering
  \includegraphics[width=\textwidth]{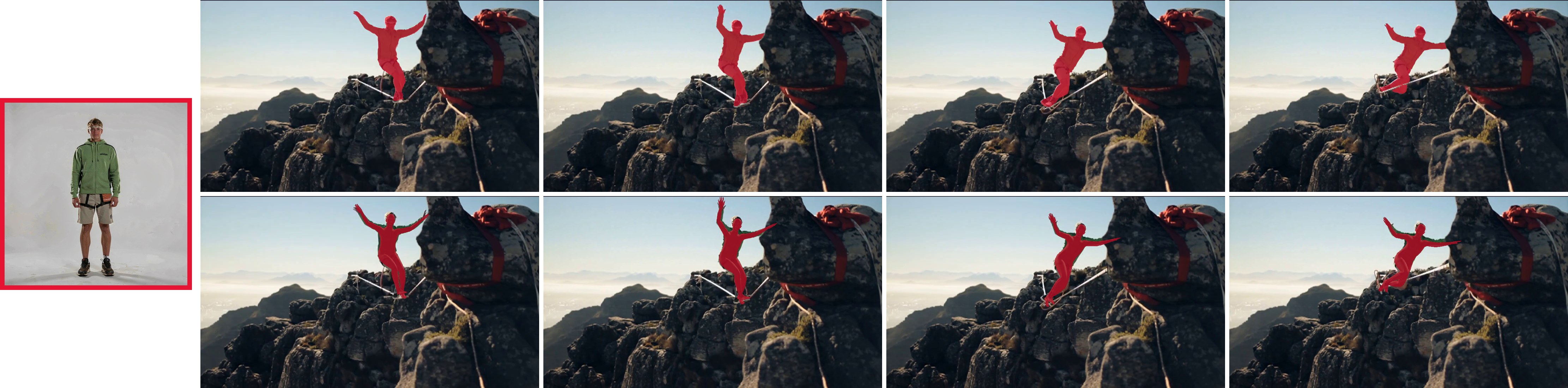}\\[3pt]
  \includegraphics[width=\textwidth]{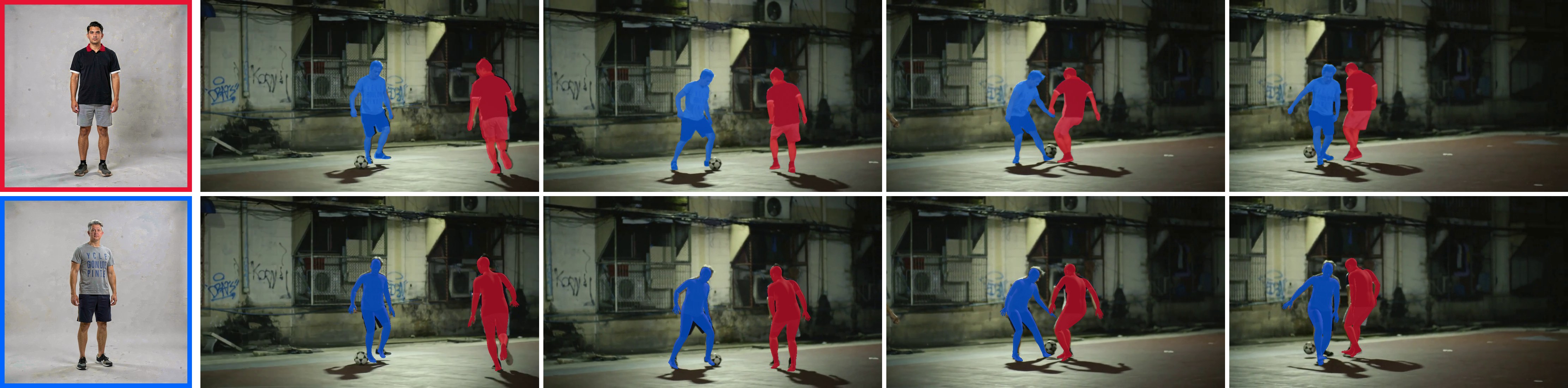}\\[3pt]
  \includegraphics[width=\textwidth]{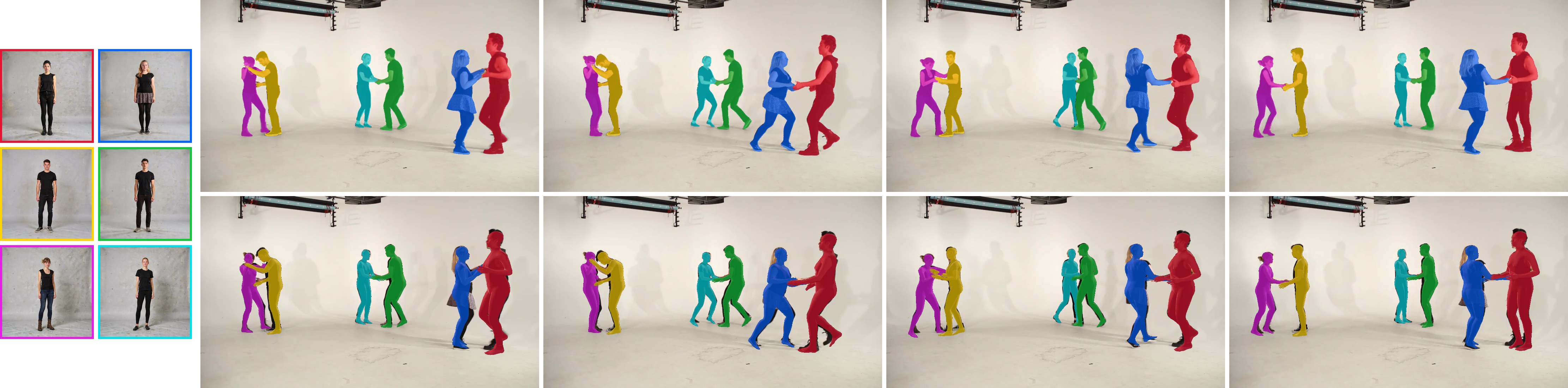}
  \caption{\textbf{Training samples.} For each clip, we show the identity images synthesized with FLUX.2~[klein]~\cite{flux2} (left), the subject masks from SAM~3~\cite{carion2025sam3} (top), and the 3D bodies recovered with Multi-HMR~2~\cite{fiche2026multihmr2} (bottom). Colors match each identity image to its corresponding subject.}
  \label{fig:supp:data}
\end{figure*}

Our training set consists of short, single-shot clips extracted from licensed stock footage at 24\,fps. We segment and track subjects with SAM~3~\cite{carion2025sam3}, retaining subjects detected with confidence $\ge 0.5$, tracked across at least half of the clip, and spanning at least 15\% of the frame height; we keep clips containing at most six valid subjects. To build each subject's canonical identity image, we rank up to 16 candidate frames by sharpness and face visibility, combine the top four into a full-body image on a gray background, and convert it into a frontal A-pose. Finally, we smooth the recovered 3D poses and express them using a neutral body shape (Section~\ref{sec:method:controls}). Representative training samples are shown in Figure~\ref{fig:supp:data}.

\section{Evaluation Sets and Baselines}
\label{sec:supp:eval}

\noindent\textbf{Joint control (Table~\ref{tab:main}).} For single-subject evaluation, \emph{reconstruction} uses 40 held-out clips, each supplying its own identity, motion, box track, and caption. In \emph{composition}, we construct 30 test clips by drawing each control from a different clip, with captions combining a description of the identity image with the action and setting of the motion clip. For multi-subject evaluation, we automatically filter 958 held-out multi-subject clips down to 211 candidates and manually vet them to keep 34 two-subject layouts, using their real box tracks to build 20 test clips per setting. In \emph{different motion}, each subject keeps its own motion; in \emph{same motion}, all subjects perform a single shared motion, removing the action as a cue for distinguishing them. Identities are drawn from other clips, the order of identity images is shuffled relative to the subjects' left-to-right positions, and captions contain no position words. Table~\ref{tab:supp:parity} lists how each method receives these inputs.

\begin{table*}[t]
\centering
\footnotesize
\setlength{\tabcolsep}{3pt}
\begin{tabular}{lll}
\toprule
Method & Identity & Motion and trajectory \\
\midrule
\rowcolor{ctrlsep}MoTIF & A-pose image per subject & skeleton and box track as separate controls \\
\rowcolor{ctrlsep}MiniMax-H3~\cite{minimaxh3} & reference image & skeleton video and filled box video as separate references \\
\rowcolor{ctrlsep}LynnReal-Omni~\cite{lynnreal} & reference image & skeleton video and box video as separate references \\
\rowcolor{ctrlsep}Pika-H3-Flex~\cite{pikaflex} & reference image & as MiniMax-H3 \\
\rowcolor{ctrlcomb}Bernini~\cite{bernini} & reference image & skeleton drawn inside the box track, as source video \\
\rowcolor{ctrlcomb}VACE-14B~\cite{vace} & subject cut-out on white & skeleton drawn inside the box track, as control video \\
\rowcolor{ctrlcomb}Wan2.2-VACE-Fun~\cite{videoxfun} & image padded to 16:9 & skeleton drawn inside the box track, as control video \\
\rowcolor{ctrlcomb}LTX-2.3~\cite{ltx2} & cut-out pasted into a synthetic first frame & skeleton drawn inside the box track, via IC-LoRA \\
\rowcolor{ctrlcomb}LTX-2.5~\cite{ltx2} & reference sheet (face and A-pose body) & skeleton drawn inside the box track, via IC-LoRA \\
\bottomrule
\end{tabular}
\caption{\textbf{Inputs to each method in Tables~\ref{tab:main} and~\ref{tab:multimotion}.} All methods receive the same identity images, skeleton, box track, and caption, each in its native format.}
\label{tab:supp:parity}
\end{table*}

\noindent\textbf{Misaligned orientation (Figure~\ref{fig:orientation-robustness}).} We use 50 single-subject clips whose original facing ranges from frontal to back-facing. For each clip, we render the extracted skeleton from a camera rotated by $\phi\in\{0^\circ,30^\circ,45^\circ,60^\circ,90^\circ\}$ about the vertical axis while keeping the caption and box track unchanged. Baselines receive the same rotated skeleton in their native pose format placed inside the box track, together with the identity image and caption.

\noindent\textbf{Text trajectory (Figure~\ref{fig:orientation-robustness}\subref{fig:textloc}).} We use single-subject clips of walking or running, each paired with four directional instructions: left to right, right to left, toward the camera, and away from the camera. Captions follow a single static-camera template, and the skeleton is identical across all four instructions so that only the caption specifies the direction. All methods receive the same caption and subject-centered skeleton.

\noindent\textbf{Temporal composition (Table~\ref{tab:multimotion}).} Each subject follows motion A, then an interval without motion control where only the box track is given, and then motion B, chosen as a natural continuation of A (\eg, running followed by a basketball jump shot). Across the interval without motion control, the box follows a smooth path from the end of A to the start of B. We construct 30 single-subject and 20 multi-subject test clips, using the multi-subject layouts described above.

\noindent\textbf{Scaling (Table~\ref{tab:multihuman-scaling}).} For each held-out single-subject motion, we generate videos with $N=2,\dots,6$ subjects performing that motion in unison. Subjects are evenly spaced in a centered line with a fixed body size so that only $N$ changes for a given motion. Each $N$-subject video uses the first $N$ identities from a fixed list drawn from 89 distinct people.

\section{Additional Quantitative Results}
\label{sec:supp:results}

\noindent\textbf{Articulation under orientation misalignment.} As shown in Section~\ref{sec:results:misalign}, MoTIF keeps the subject's orientation when the motion reference is rotated. We also benchmark the motion fidelity of MoTIF against the baselines: Table~\ref{tab:supp:orient} reports PA-MPJPE and PCK for the experiment of Figure~\ref{fig:orientation-robustness}. We find that MoTIF follows the articulation most closely: it achieves the highest PCK at every angle and consistently strong PA-MPJPE across all angles. MoTIF thus not only decouples orientation from motion, but also follows the articulation of the motion reference.

\begin{table}[t]
\centering
\setlength{\tabcolsep}{2.5pt}
\resizebox{\columnwidth}{!}{%
\begin{tabular}{lccccc|ccccc}
\toprule
 & \multicolumn{5}{c|}{PA-MPJPE$\downarrow$ (mm)} & \multicolumn{5}{c}{PCK$\uparrow$} \\
Method & $0^\circ$ & $30^\circ$ & $45^\circ$ & $60^\circ$ & $90^\circ$ & $0^\circ$ & $30^\circ$ & $45^\circ$ & $60^\circ$ & $90^\circ$ \\
\midrule
\textbf{MoTIF} & \textbf{77.3} & \textbf{83.5} & \textbf{89.2} & \textbf{92.6} & \underline{113.6} & \textbf{76.5} & \textbf{74.1} & \textbf{70.3} & \textbf{68.2} & \textbf{58.9} \\
SCAIL-2~\cite{yan2026scail2} & \underline{85.0} & \underline{94.4} & \underline{97.5} & \underline{95.1} & \textbf{113.5} & \underline{74.7} & 69.2 & \underline{67.0} & \underline{67.0} & \underline{58.7} \\
VACE-14B~\cite{vace} & 88.2 & 94.8 & 100.7 & 105.3 & 126.8 & 72.9 & \underline{69.4} & 66.6 & 63.1 & 53.2 \\
Wan-Animate~\cite{cheng2025wananimate} & 101.2 & 99.6 & 109.6 & 110.4 & 122.8 & 65.0 & 66.5 & 61.0 & 59.8 & 54.2 \\
UniAnimate-DiT~\cite{wang2025unianimatedit} & 111.8 & 115.2 & 118.6 & 128.2 & 127.4 & 60.9 & 58.1 & 58.0 & 53.3 & 52.9 \\
MimicMotion~\cite{zhang2025mimicmotion} & 120.1 & 135.0 & 137.2 & 128.3 & 141.1 & 58.4 & 52.0 & 52.7 & 55.3 & 52.2 \\
MultiAnimate~\cite{hu2026multianimate} & 123.9 & 124.1 & 124.4 & 141.8 & 160.2 & 55.6 & 54.0 & 53.9 & 46.5 & 41.0 \\
Animate-X++~\cite{tan2025animatexpp} & 144.2 & 135.4 & 152.0 & 158.1 & 171.7 & 46.0 & 47.8 & 43.5 & 40.2 & 36.7 \\
\bottomrule
\end{tabular}}
\caption{\textbf{MoTIF preserves articulation under orientation misalignment.} MoTIF performs consistently well across all angles as the skeleton is rotated by up to $90^\circ$. Best in \textbf{bold}, second best \underline{underlined}.}
\label{tab:supp:orient}
\end{table}

\end{document}